\documentclass[letterpaper, 10 pt, conference]{ieeeconf}
\IEEEoverridecommandlockouts
\usepackage{graphicx}
\usepackage{amsmath}
\usepackage{amssymb}
\usepackage[dvipsnames]{xcolor}
\usepackage{xspace}
\usepackage{url}
\usepackage{array}
\usepackage{booktabs}
\usepackage{siunitx}
\usepackage{makecell}
\usepackage{gensymb}
\usepackage{svg}
\usepackage{multirow} 

\usepackage[scaled=1]{inconsolata}

\usepackage{subcaption}
\usepackage{bytefield}
\usepackage{multirow}
\usepackage{glossaries}
\glsdisablehyper 
\usepackage[normalem]{ulem}
\usepackage{pgfplots}
\usepackage{tikz}
\usepackage{cite}    
\usepackage{tabularx}
\usepackage{tikz}
\usetikzlibrary{calc,pgfplots.groupplots}
\definecolor{scenicblue}{RGB}{42,120,214}
\definecolor{tfrorange}{RGB}{235,104,52}
\definecolor{gridgray}{RGB}{230,229,225}
\definecolor{inkgray}{RGB}{82,81,78}
\pgfplotsset{
  compat=1.18,
  scenic/.style={scenicblue, line width=1.1pt},
  tfr/.style={tfrorange, line width=1.1pt},
  clean/.style={
    axis line style={inkgray, line width=0.4pt},
    axis x line*=bottom, axis y line*=left,
    tick style={inkgray, line width=0.4pt},
    tick label style={font=\scriptsize, color=inkgray},
    label style={font=\scriptsize},
    title style={font=\small, text height=1.6ex, text depth=0.3ex},
    minor tick num=0, yminorgrids=false,
    ymajorgrids, grid style={gridgray, line width=0.4pt},
    legend style={font=\scriptsize, draw=none, fill=none, legend columns=2, /tikz/every even column/.append style={column sep=6pt}},
    legend image post style={line width=1.1pt},
  },
}

\definecolor{myblue}{HTML}{2980B9}
\definecolor{mygreen}{HTML}{28B463}

\makeatletter
\let\NAT@parse\undefined
\makeatother

\usepackage[hidelinks]{hyperref}
\hypersetup{
    hidelinks
}

\newcommand{\authorList}{Jason Hughes, Fernando Cladera, Shenbagaraj Kannapiran, Zachary Ravichandran, \\ Vijay Kumar, Camillo J. Taylor}

\newif\ifdraftcolor

\draftcolortrue 

\ifdraftcolor

\else

\fi 

\newcommand{\semanticquery}[1]{\texttt{\color{Bittersweet}`#1'}}
\newcommand{\classlabel}[1]{\texttt{\color{RoyalPurple}#1}}

\title{\LARGE\bf Scenic: Real-Time Open-Set 3D Scene Graphs from Overhead UAVs}   

\author{\authorList
\thanks{The authors are with the GRASP Laboratory at the University of Pennsylvania. Correspondence can be addressed to \texttt{jasonah@seas.upenn.edu}. We acknowledge support from ARL DCIST CRA W911NF-17-2-0181, the DARPA Triage Challenge under grant \#HR001123S0011, NSF Grant CCR-2112665, and the NSF Graduate Research Fellowship Program. Any opinions, findings, conclusions, or recommendations expressed in this material are those of the authors and do not necessarily reflect the views of DARPA or the U.S. Government.}}%
\begin{document}
\IEEEaftertitletext{%
  \begin{center}
    \includegraphics[width=\textwidth, trim={2em 2em 4em 4em}, clip]{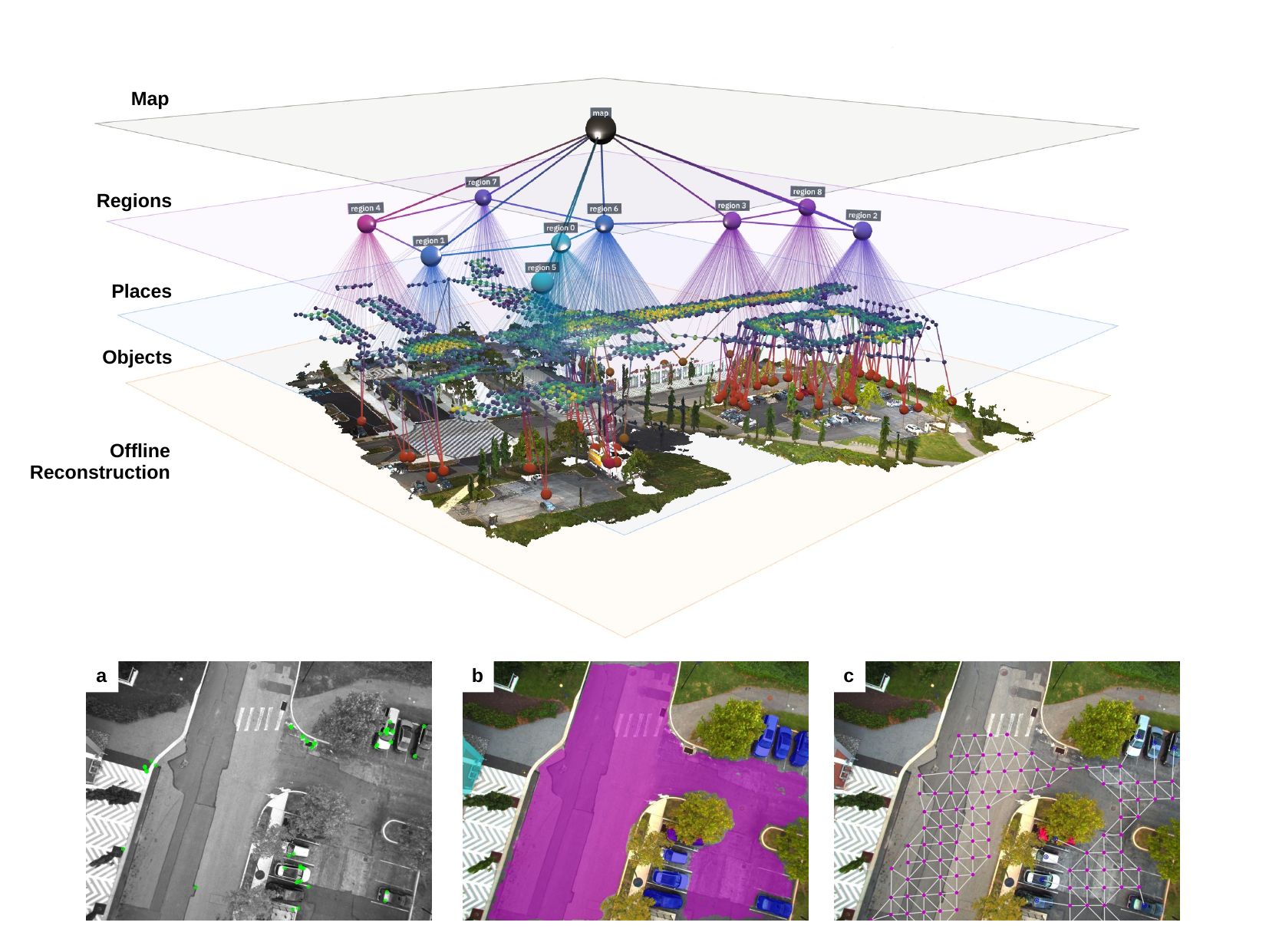}
    \captionof{figure}{The Scenic system produces an open-set metric semantic 3D scene graph from a single nadir camera, GPS and IMU on an overhead Unmanned Aerial Vehicle (UAV). (a) A feature detection and tracking system enables GPS-aided visual inertial odometry. (b) An open-set segmentation model detects traversable places and relevant objects. (c) Masks are discretized into nodes and edges. Place and object nodes are tracked image-to-image, localized in the map frame and clustered into regions. Scenic is optimized to produce scene graphs in real time on size, weight, and power-constrained platforms (SWaP). The dense reconstruction is generated offline for visualization purposes only.}
    \label{fig:scenic}
  \end{center}%
}
\maketitle

\begin{abstract}
Scene graphs provide an efficient and expressive representation for robot task planning and navigation in large-scale field deployments. By embedding both semantics and traversability information, effective scene graphs enable robots to perform a variety of downstream tasks. In practice, robots operating in large-scale unstructured environments often lack access to high-quality, up-to-date scene graphs, and constructing a new graph is time-consuming, whether done through online exploration or teleoperation. Overhead UAVs provide a fast and efficient way to create scene graphs, as they can rapidly explore large environments without facing obstacles and benefit from a high vantage point. However, existing scene graph construction methods are targeted towards ground robots, as they derive objects, places, and regions from a dense reconstruction, which is challenging for an overhead UAV to produce. We introduce Scenic, an online open-set scene graph constructor for an overhead UAV equipped with a single downward-facing camera, IMU and GPS. Scenic discretizes places directly from segmentation masks, scores their traversability and localizes objects and places by multi-view back-projection onto a locally planar ground model using only the sparse landmarks of its GPS-aided visual-inertial odometry (GVIO) system. The system runs in real time on SWaP constrained hardware. We evaluate Scenic on five sites spanning urban to rural environments and show a $5.8\times$ decrease in object localization error and a $21\times$ decrease in misclassifications of traversable nodes compared to existing methods. More information is available at: \texttt{https://jhughes50.github.io/scenic/}.

\end{abstract}

\section{Introduction} \label{sec:intro}

Deploying ground robots in unstructured and unknown outdoor environments is critical for missions such as disaster response, search and rescue, and surveillance \cite{hu2026disaster}. To operate efficiently in these settings, an unmanned ground vehicle (UGV) typically needs a prior map of the environment, one that encodes both where to go, given a high-level task, and how to get there safely and efficiently. While UGVs can explore without a prior map, exploration is often inefficient and time-consuming, making it infeasible in large-scale settings.

Scene graphs have emerged as a powerful representation for robot mapping because they capture an environment at multiple levels of abstraction in a single structure \cite{hughes2022hydra}. Nodes represent objects, places, and higher-level regions, while edges encode spatial relationships among them, allowing a planner to reason at whichever level the task calls for.
These representations facilitate complex semantic understanding and planning, as they enable queries such as \semanticquery{locate a building that is surrounded by trees} or \semanticquery{is the parking lot navigable} \cite{batra2025spatialthinkerreinforcing3dreasoning}.

Still, the utility of scene graphs is predicated on the availability of an up-to-date graph.
Using satellite or aerial imagery to generate a scene graph is feasible~\cite{Li2024STARAF}, but the scene graph will only be as up-to-date as the imagery.
Building or updating a scene graph with a UGV requires the robot to explore or to be teleoperated across the entire area, which may be infeasible due to untraversable terrain or autonomy failures..
Scene graphs have been generated with low-altitude Unmanned Aerial Vehicles (UAVs)~\cite{gai2026uss}. However, these systems are affected by constraints similar to those of UGVs, as they operate in obstacle-rich environments.

Overhead UAVs are well-suited to build scene graphs quickly. They can scan large environments and fly unimpeded over terrain and obstacles. An overhead view captures enough detail to give a UGV a strong prior on how the environment is structured and where objects of interest lie. Despite this fit, there is little prior work on constructing scene graphs from overhead platforms.

Most work on scene graph construction has been developed for indoor and ground robots \cite{hughes2022hydra, rosinal2021kimera, gu2024conceptgraphs} and requires dense local reconstruction from depth sensing.
These constraints do not suit overhead UAVs: stereo baselines are too short for useful depth, so a single downward-facing camera is the most realistic option.
What the overhead, outdoor setting offers instead is a near-planar ground surface, segmentation operating on nadir imagery, and a GPS-aided state estimate, which help us solve challenges like accurately localizing nodes on the ground and estimating traversability from altitude.

We present Scenic, an online open-set scene graph constructor for an overhead UAV equipped with a single downward-facing camera, IMU and GPS. Scenic takes a stream of nadir imagery and a set of object and traversable place classes, which can be changed in flight, and incrementally builds a graph of objects, places, and regions in a fixed geo-referenced frame. Places are discretized directly from segmentation masks and carry a traversability score derived from the distance to the mask borders. Objects and places are localized by back-projecting their observations through bundle-adjusted camera poses onto a locally planar ground model, using only the sparse landmarks from the visual-inertial odometry. Each node carries an uncertainty based on the agreement of its estimates. The graph persists across revisits, merging re-observed nodes in constant time, and clusters places into regions that give a planner a coarse graph over the finer place layer.

To sum up, the contributions of this paper are:
\begin{enumerate}
    \item We present a \textbf{novel method for online open-set scene graph construction} that generates a \textbf{3D scene graph without using dense depth}. Objects, places, and regions are derived from a single downward-facing camera, 9-DoF IMU and GPS. 
    \item We provide accurate metric localization of scene graph nodes from multi-view geometry by localizing each node
   from bundle-adjusted landmarks.
\end{enumerate}
We evaluate the performance of our system on five outdoor sites spanning urban to rural environments against hand-labeled orthomosaics. We also compare our work with another aerial graph system using the same flight data, provide an analysis of the traversability scoring, and demonstrate that the resulting graph supports UGV path planning.

The code and test data of Scenic will be made open source upon paper acceptance.

\section{Related Work} \label{sec:related-works}

3D scene graphs were first introduced as a hierarchical representation that grounds objects, rooms, and buildings within a single structure \cite{armeni2019scenegraph} and subsequent work has focused on constructing them automatically from sensor data.
Kimera \cite{rosinal2021kimera} builds a metric-semantic mesh from stereo or RGB-D input and visual-inertial odometry and derives objects, places, and rooms from the dense mesh. Hydra \cite{hughes2022hydra} makes this construction incremental and real-time, extracting place nodes from the free space of a volumetric map and rooms from the topology of the place graph. Open-vocabulary variants replace fixed labels with vision-language features: ConceptGraphs \cite{gu2024conceptgraphs} builds an object graph from RGB-D segments fused into point clouds, HOV-SG \cite{werby2024hovsg} adds floors, rooms, and a navigation graph, and Clio \cite{Maggio2024Clio} clusters open-set objects and places on top of Hydra according to a task specification. Terra \cite{samuelson2026terra} extends the hierarchy outdoors with a terrain-aware place layer for a ground robot, but builds it from LiDAR and camera data in sequential offline phases. All these works require dense depth as an input and thus rely on depth sensors, which are unreliable on overhead UAV platforms.

Mono-Hydra++ \cite{udugama2026monohydra} emulates the depth sensor by predicting metric depth from monocular RGB images and runs in real-time indoors. The main limitation of this approach is that the model is trained and evaluated at indoor ranges. Monocular depth error increases with distance, so the model provides no reliable estimate for a nadir camera at altitude. Across all of these works, every layer inherits its geometry from a dense local reconstruction (a mesh or fused point cloud from depth, stereo, LiDAR, or a depth network) and places are calculated from the free space of that reconstruction. Scenic keeps the same layered abstraction but derives each layer without a dense reconstruction.

A separate line of work uses a UAV to build a map that a ground robot then plans on. Early systems produce terrain or traversability rasters from aerial imagery \cite{delmerico2017active, peterson2018aerial}. SPOMP \cite{miller2024spomp} extends this to a semantic orthomap from closed-set segmentation, shared with ground robots for planning and localization. HALO \cite{halo2025} builds a dense open-vocabulary feature grid from a single camera with GPS and IMU, pairing occupancy with vision-language embeddings for language-conditioned exploration. Both build a heavyweight dense reconstruction of the environment online, which is a different goal from ours, that is to build a sparse symbolic representation that a task planner can consume directly.

Closest to our work, Cladera et al.\ \cite{clader2025airground} builds an object-centric 2D metric-semantic graph online from a UAV and shares it opportunistically with a UGV, and later extended this to heterogeneous teams \cite{ravichandran_spine_ht}. The graphs presented in these works are sparse by construction, with at most one place node taken per frame from the largest traversable mask. Nodes are localized by a single view with a GNSS/INS estimated pose, with no persistence across revisits. 
Scenic improves on this by providing metric localization from multiple-view geometry rather than single-view projection while still leveraging a similar lightweight representation.

\section{Scenic: Constructing Scene Graphs From Nadir Imagery} \label{sec:method}
\begin{figure} [t!]
    \centering
    \includegraphics[width=\linewidth]{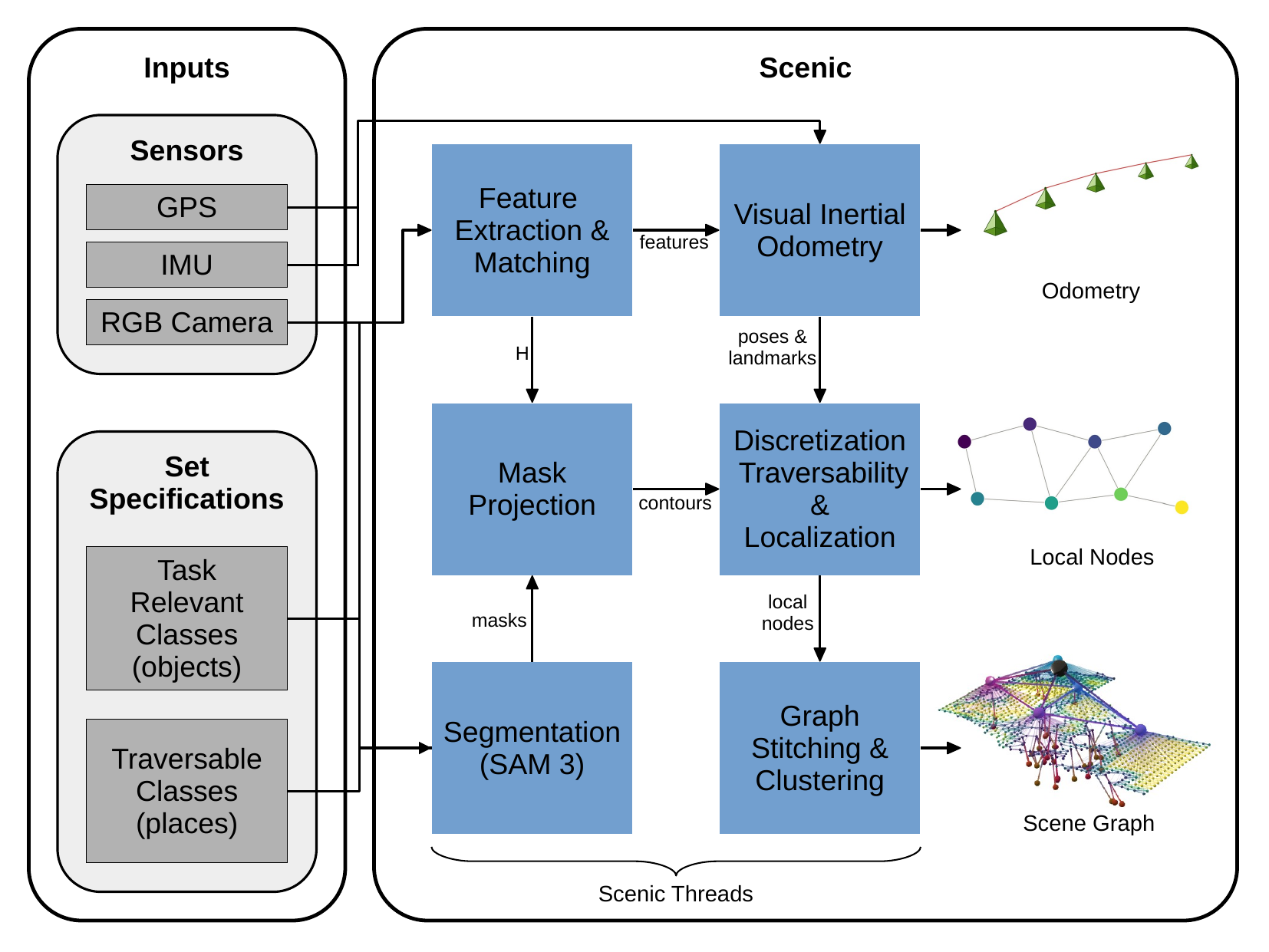}
    \caption{The Scenic system design. It takes in nadir RGB imagery, a 9-DoF IMU, GPS, object labels and place labels and produces a 3D scene graph in real time through parallelization.}
    \label{fig:system-design}
\end{figure}

\begin{figure*}[!h]
    \centering
    \begin{subfigure}{0.49\textwidth}
        \centering
        \includegraphics[width=\linewidth]{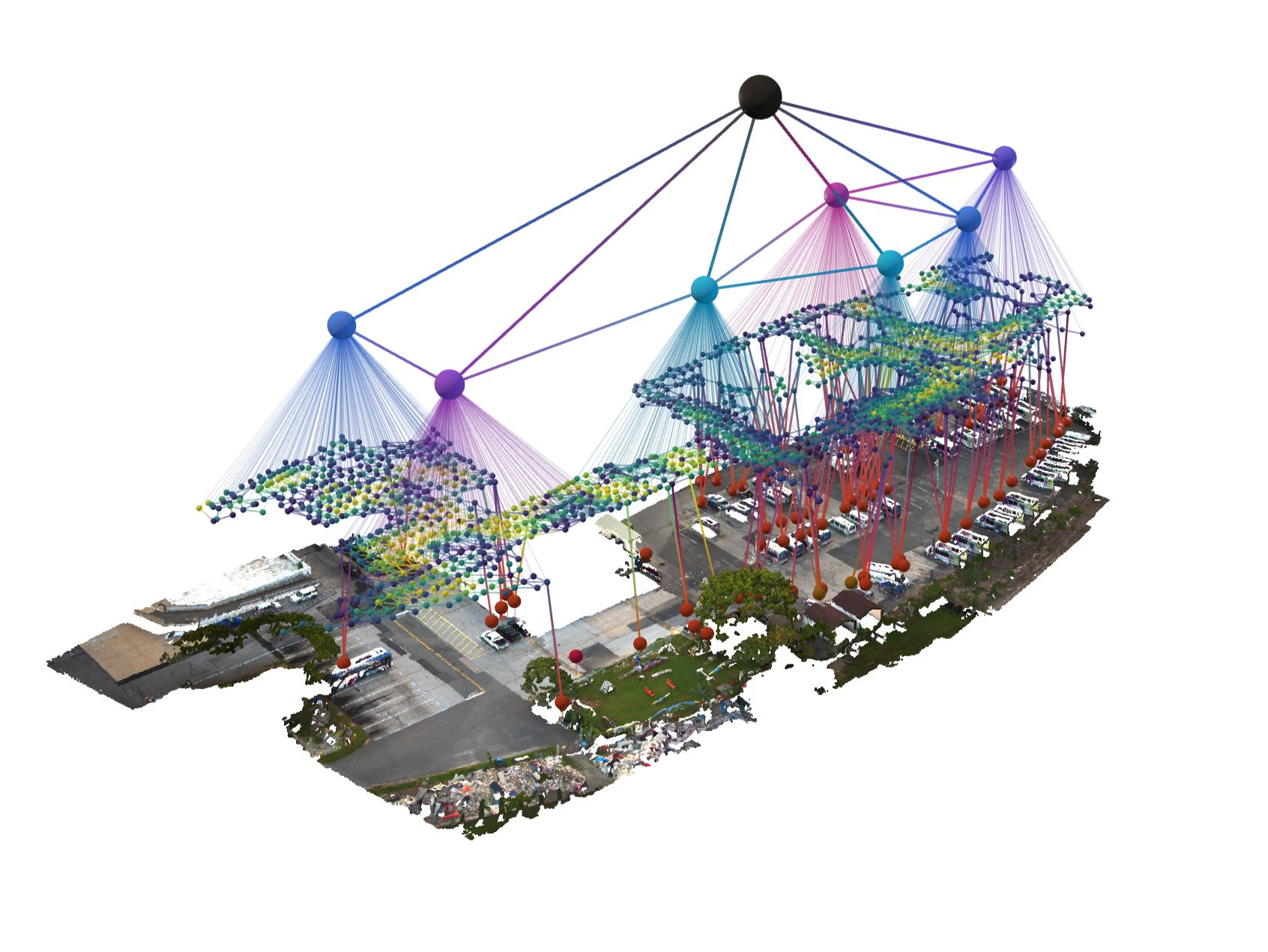}
        \caption{Industrial}
        \label{fig:industrial}
    \end{subfigure}
    \,
    \begin{subfigure}{0.49\textwidth}
        \centering
        \includegraphics[width=\linewidth]{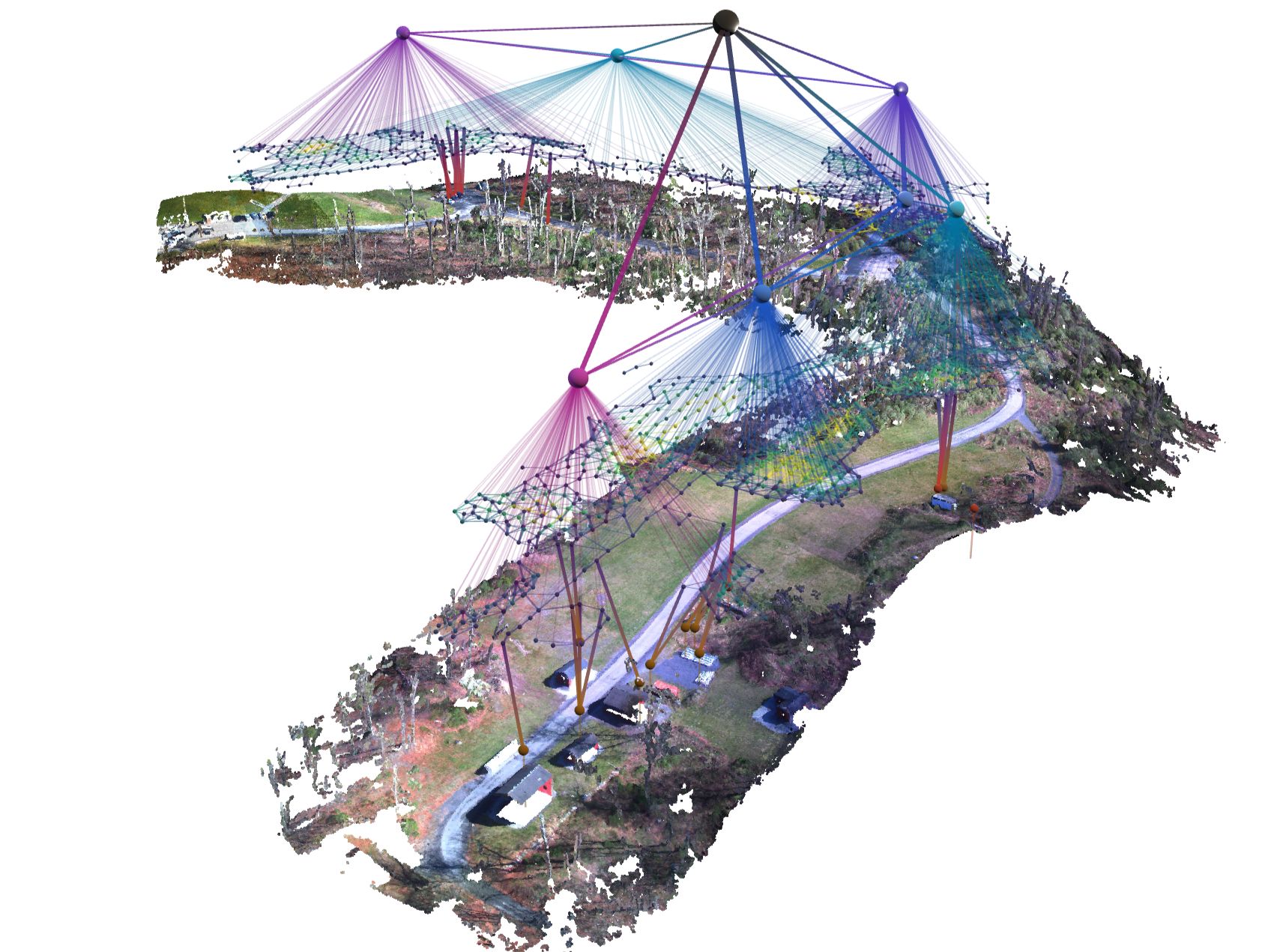}
        \caption{Rural}
        \label{fig:rural}
    \end{subfigure}
    \caption{Scene graphs generated by Scenic on our Industrial\,(a) and Rural\,(b) datasets. Each graph is layered with object nodes on the bottom, then places colored by their traversability score and regions. (a) uses \classlabel{road} as the place class while (b) uses \classlabel{road} and \classlabel{grass}. The graphs are plotted over an offline 3D-reconstruction to show their localization and semantic accuracy.}
    \label{fig:graphs}
    \vspace{-.5cm}
\end{figure*}

Scenic takes a stream of nadir images with a 9-DoF IMU and GPS. A list of object classes and traversable place classes are provided up front but can change during the flight. A scene graph $\mathcal{G}$ of three different layers of nodes and edges is maintained in a fixed geo-referenced frame. An \textit{object} node is defined by its class, a position, and a localization uncertainty. A \textit{place} node is defined by a class, a position, an uncertainty, and a traversability score in $[0,1]$. A \textit{region} node carries a class, a centroid location, and the set of places it groups. Place--place edges connect adjacent places on the same surface, place--object edges connect an object to the places from which it was observed, and region--region edges exist wherever a place edge crosses between two regions. The graph is updated incrementally as frames arrive.

Fig.~\ref{fig:system-design} shows the Scenic pipeline. Each block owns a thread with a bounded input queue, so a slow stage drops frames rather than stalling the others. The pipeline begins by running feature extraction (Sec.~\ref{sec:tracking}) and segmentation (Sec.~\ref{sec:seg}) on the imagery. The masks are projected between frames (Sec.~\ref{sec:masks}) using a homography from Sec.~\ref{sec:tracking} and are then discretized, analyzed for their traversability and localized (Sec.~\ref{sec:places}) using the camera pose from the GVIO (Sec.~\ref{sec:vio}). Finally, nodes are associated and stitched frame-to-frame and clustered (Sec.~\ref{sec:graph}).

\subsection{Feature Extraction \& Matching}
\label{sec:tracking}
Frames are related to one another with ORB features \cite{rublee2011orb}. To keep features spatially distributed, the image is divided into cells and a fixed number of features is extracted from each cell. 
The features are matched to those of the previous frame and used to fit a frame-to-frame homography.  

\subsection{Segmentation}
\label{sec:seg}
Segmentation uses SAM~3 \cite{carion2025sam3}, an open-set model that returns instance masks given a list of text prompts. The object and traversable class lists are supplied as prompts and can be replaced at any time during flight. We use the Ultralytics \cite{ultralytics} implementation of SAM~3 in image mode, at half precision, exported as a frozen TorchScript graph and executed from C++ so that it shares the process with the rest of the pipeline.

\subsection{Mask Projection}
\label{sec:masks}
Segmentation runs below camera rate and asynchronously, so the masks describe a frame in the past. Mask projection reconciles the two rates. It runs on every frame and maintains a set of tracked instances, defined by an outer polygon and a class.
On each frame, the frame-to-frame homographies from the tracker are chained from the last processed frame to the current one and every instance's polygon is warped forward, so the set always describes the current image.

When a new set of detections arrives, each mask is reduced to its largest connected component as a simplified polygon following Douglas--Peucker~\cite{douglas1973reduction}. The polygon is warped from the frame it was segmented in to the current frame. Warped measurements are associated with tracked instances of the same class by the intersection over union of their convex hulls.
Unmatched instances can be recovered for up to five frames when tracking is lost. When polygons are tracked for at least two frames they are sent on to be discretized.

\subsection{GPS-Aided Visual-Inertial Odometry (GVIO)}
\label{sec:vio}

Scenic has its own GPS-aided VIO system to enable accurate localization and tracking of graph nodes. The feature front end follows ORB-SLAM \cite{murartal2015orbslam} and we refer the reader to their manuscript for more details. We focus on necessary changes for an accurate monocular VIO system at altitude with a nadir camera.

Over open terrain nearly every feature lies on the ground plane, so the essential matrix is degenerate~\cite{hartley2004multiple} forcing the use of a homography between frame pairs. Our flights are near-fronto-parallel over flat ground, where ORB-SLAM's \cite{murartal2015orbslam} triangulation test to disambiguate homographies fails under these conditions. We use the known planar geometry of the scene to our advantage. After discarding decompositions that place the correspondences behind either camera, we take the one whose plane normal is closest to the optical axis, since for a nadir camera the ground normal and the viewing direction coincide.
Keyframes are promoted on accumulated flow rather than tracked-feature ratios which may barely change at altitude. 
Non-keyframes are tracked by PnP, or by IMU rotation and scaled two-view translation if PnP fails, and corrected after each solve.

We use a sliding window bundle adjustment backend built on GTSAM~\cite{dellaert2012factor}. The window holds the twelve most recent keyframes, linked by preintegrated IMU factors~\cite{forster2016manifold}, constrained by a unary GPS position factor when a fix is available, and by one smart projection factor~\cite{carlone2014smart} per tracked feature. The backend runs asynchronously from the front end using the Levenberg-Marquardt optimizer. As smart factors carry no landmark variable, the cost does not grow even with several hundred factors per solve, and we are able to bundle-adjust in real time.

\subsection{Local Mapping}
\subsubsection{Discretization}
\label{sec:places}

This stage turns tracked polygons into place and object nodes with image-space edges, then localizes them in the geo-referenced frame. Each place instance is discretized by seeding a lattice of nodes over its polygon at a fixed pixel spacing, keeping only lattice points that lie within the polygon.
Each object instance receives a single node at its mask centroid. Nodes are carried from frame-to-frame with the homography. 
Place--place edges come from a Delaunay triangulation, keeping an edge only if it is shorter than a maximum length, its midpoint lies inside a traversable polygon and it does not cross an object mask. Each confirmed object is connected to the nearest confirmed place within a maximum distance. 

\subsubsection{Traversability} \label{sec:trav}
Each frame, a place node's distance to the nearest polygon boundary is measured and smoothed with an exponential average, the result is then normalized by a maximum distance to give a score in $[0,1]$. This quantifies the node's traversability.

\subsubsection{Localization}
\label{sec:loc}
Node localization runs each time GVIO completes a solve. The ground plane is fit by least squares to the landmarks that fall within the place polygon. If not enough landmarks fall within the polygon we search for landmarks with similar depth outside the polygon.
The plane is validated by back-projecting each landmark's own pixel through its keyframe pose and comparing the result to the landmark's bundle-adjusted position. 
Each place node's pixel coordinate is undistorted and back-projected through the pose of the frame it was observed in and intersected with the fitted ground plane to estimate its position. 
A place node's position is finally calculated as the median of its estimates over frames it was observed in and its uncertainty is its median absolute deviation. Objects are localized as the median position of the landmarks that fall inside their mask.
Finally, nodes that leave the field of view are committed to the scene graph.

\subsection{Graph Stitching \& Clustering}
\label{sec:graph}
The final thread accumulates local nodes into a persistent graph. Nodes are updated in place as their positions and scores are refined. When the UAV returns to an area it has already mapped, the segmentation starts new instances and discretization seeds new nodes on top of old ones. To reconcile them, localized nodes are indexed in a spatial hash, and each new node is tested against stable nodes of the same class within a specified radius. If a new node is merged into an old one, it takes on the position with the lower uncertainty and the higher traversability score and edges are reassigned. New place nodes that do not merge are connected to the nearest existing place nodes, closing the graph across passes. Both operations cost a constant number of hash lookups per node.

There is no dense reconstruction to inform place clusters or regions, so we cluster places using $k$-means, with $k$ set from a target number of places per region and warm-started from the previous solution so that region membership is stable between updates. Each region is defined by its centroid, its member places, and the mean of their traversability scores, and regions are connected wherever a place edge joins their members. Example scene graphs generated by Scenic are shown in Fig.~\ref{fig:scenic} and Fig.~\ref{fig:graphs} plotted on offline 3D reconstructions from OpenDroneMap \cite{odm2020} to demonstrate their localization and semantic accuracy.

\section{Experimental Setup} \label{sec:experiments}

\subsection{Hardware} \label{sec:hardware}

We capture data on an overhead UAV featuring 
a FLIR Blackfly-S BFS-U3-32S4C-C 3.2\,MP camera with a Kowa LM3NCM-WP 5\,mm lens, VectorNav VN100-T 9-DoF IMU, and a ZED-F9P GNSS module. Data capture is performed onboard the UAV, on an NVIDIA Jetson Orin NX embedded computer. 
The UAV also features an ARKV6X flight controller that is used to run pre-defined coverage waypoint missions.

\subsection{Dataset} \label{sec:datasets}

We evaluate Scenic on five sites, summarized in Tab.~\ref{tab:datasets}, spanning a mock village of shipping containers and small buildings (Village), a rural roadway and town (Rural), two urban areas with large parking lots (Industrial, Office park), and a summer camp (Camp). Offline reconstructions were generated with Open Drone Map~\cite{odm2020} to produce an orthomosaic that serves as ground truth. Both the orthomosaic and Scenic are geo-referenced from the same GPS receiver, so the two share a common error. We test with the object classes \classlabel{building} and \classlabel{vehicle} as they are abundant in all five datasets. The class \classlabel{road} was used for places as it is the only terrain class consistent across all five datasets.
 
\begin{table}[t]
\centering
\caption{Evaluation sites. Area is the bounding box of the graph. Building and vehicle objects are hand labeled from offline orthomosaics.}
\label{tab:datasets}
\small
\begin{tabular}{lrrrr}
\toprule
Site & Area (ha) & Alt. (m) & Bldg. & Veh. \\
\midrule
Village     & 1.4 & 40 & 10 & 4  \\
Rural       & 8.2 & 50 & 8  & 7  \\
Industrial  & 1.6 & 30 & 5  & 56 \\
Office park & 2.2 & 30 & 4  & 32 \\
Camp        & 2.4 & 40 & 14 & 5  \\
\bottomrule
\end{tabular}
\end{table}

\section{Results} \label{sec:results}

We compare Scenic against that of Cladera et al. \cite{clader2025airground}, the only other outdoor UAV scene graph generator, using the same flight data. We use a detection and masking confidence of 0.2 as set in the open source repository. Scenic uses a detection confidence threshold of 0.3 on every site. Cladera et al. detects with Grounded-SAM2 and Scenic with SAM~3, so the comparison covers how the systems deal with detections over multiple frames and localize objects and places in the graph. 

We evaluate on two axes of comparison between these works: object detection, localization and traversability accuracy. We also perform evaluations of Scenic against a labeled orthomosaic to assess the accuracy of the traversability score. Finally, we report a runtime analysis for the different subsystems of Scenic on different embedded platforms to show Scenic is a real-time system for UAVs.

\subsection{Object Detection and Localization}
\label{sec:results_objects}

To evaluate object detection and localization we measure the planar distance from the node to the nearest edge of the labeled object in the orthomosaic. A node that falls inside the object has zero error. A node is measured to the nearest object of its corresponding class, so a large building that produces two nodes contributes two true positives, but recall is measured over distinct objects. Nodes that coincide with another node of the same class are re-detections and are excluded from both counts. Every other unlabeled node is a false positive.

\begin{figure*}[t]
\centering
\begin{tikzpicture}
\begin{groupplot}[
  group style={group size=3 by 1, horizontal sep=10pt, yticklabels at=edge left},
  clean, width=0.37\textwidth, height=3.4cm,
  ybar, /pgf/bar width=5pt,
  ymin=0, ymax=1, ytick={0,0.25,0.5,0.75,1},
  symbolic x coords={Village,Rural,Industrial,Office park,Camp}, xtick=data,
  x tick label style={rotate=25, anchor=north east, font=\scriptsize, xshift=2pt, yshift=1pt},
  enlarge x limits=0.14,
  legend image code/.code={\fill[#1] (0cm,-0.08cm) rectangle (0.25cm,0.08cm);},
]
\nextgroupplot[title=Precision, legend to name=prflegend]
\addplot[fill=scenicblue, draw=none] table[x=site, y=sP] {plots/data/prf.dat}; \addlegendentry{Scenic}
\addplot[fill=tfrorange, draw=none] table[x=site, y=tP] {plots/data/prf.dat}; \addlegendentry{Cladera et al.~\cite{clader2025airground}}
\nextgroupplot[title=Recall]
\addplot[fill=scenicblue, draw=none] table[x=site, y=sR] {plots/data/prf.dat};
\addplot[fill=tfrorange, draw=none] table[x=site, y=tR] {plots/data/prf.dat};
\nextgroupplot[title=F$_1$]
\addplot[fill=scenicblue, draw=none] table[x=site, y=sF] {plots/data/prf.dat};
\addplot[fill=tfrorange, draw=none] table[x=site, y=tF] {plots/data/prf.dat};
\end{groupplot}
\node[anchor=south] at ($(current bounding box.north)+(0,1pt)$) {\pgfplotslegendfromname{prflegend}};
\end{tikzpicture}
\caption{Object detection benchmark. Object precision, recall and F$_1$ per site. $\uparrow$ is better.}
\label{fig:detection}
\vspace{-.5cm}
\end{figure*}
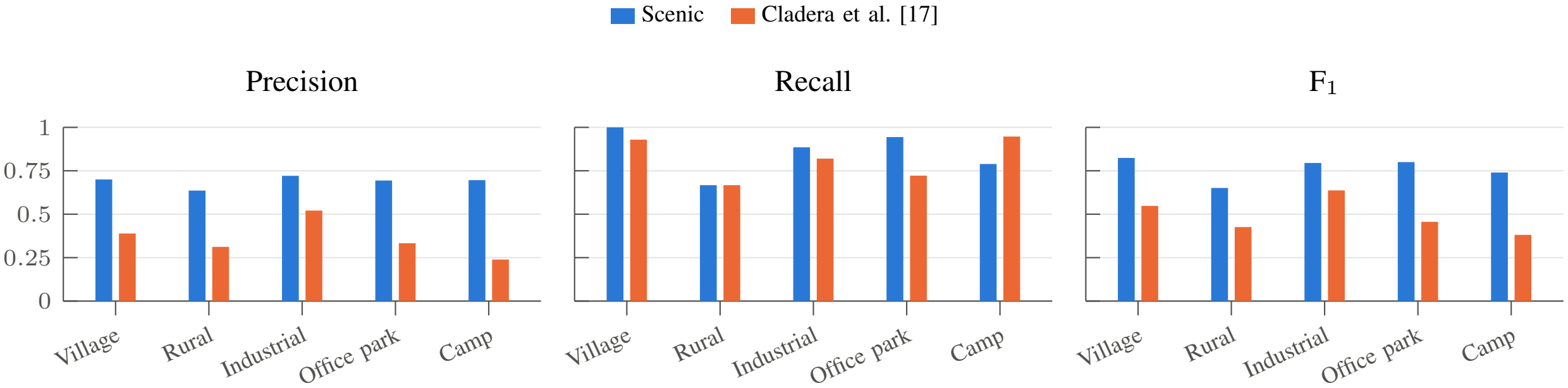

Fig.~\ref{fig:detection} summarizes detection accuracy for both systems. Scenic's precision is between 0.64 and 0.72 on every site, against 0.24--0.52 for Cladera et al., and its F$_1$ is higher by 0.15--0.36. Recall is equal to or higher on four of the five sites, with the exception of Camp, where Cladera et al. recovers 18 of 19 objects but does so with 67 false positives. Cladera et al. commits every mask that clears the threshold to a node, and the threshold must be low enough to segment the road frame after frame, so the same setting that keeps the place network connected also admits spurious objects. Scenic runs at a similarly low threshold but requires a mask to persist across tracked frames before a node is instantiated, and merges re-detections of the same object, so a single spurious mask never reaches the graph. 

\begin{table}[t]
\centering
\caption{Scenic detection and localization per class. On is the number of true positives lying on the labeled object; MAE is over true positives.}
\label{tab:perclass}
\footnotesize
\setlength{\tabcolsep}{3pt}
\begin{tabular}{l rrrrr rrrrr}
\toprule
 & \multicolumn{5}{c}{Buildings} & \multicolumn{5}{c}{Vehicles} \\
\cmidrule(lr){2-6}\cmidrule(lr){7-11}
Site & TP & FP & P & On & MAE & TP & FP & P & On & MAE \\
\midrule
Village     & 10 & 0 & 1.00 & 5  & 0.49 & 4  & 6  & 0.40 & 4  & 0.00 \\
Rural       & 7  & 4 & 0.64 & 5  & 0.55 & 5  & 4  & 0.56 & 5  & 0.00 \\
Industrial  & 5  & 0 & 1.00 & 2  & 1.38 & 57 & 24 & 0.70 & 20 & 0.90 \\
Office park & 16 & 2 & 0.89 & 11 & 0.49 & 34 & 20 & 0.63 & 16 & 0.76 \\
Camp        & 12 & 1 & 0.92 & 8  & 0.44 & 4  & 6  & 0.40 & 2  & 1.81 \\
\bottomrule
\end{tabular}
\end{table}

For Scenic, the false positives are concentrated in the vehicle class (Table~\ref{tab:perclass}). Buildings reach 0.89--1.00 precision on four sites, while vehicle precision ranges from 0.40 to 0.70. Two segmentation failure modes account for most of these. At Village the segmentation labels building shadows as vehicles, which produced all six vehicle false positives on that site. In Office park and Industrial, the confidence needed to keep the road segmented is too permissive for small objects, and several false positives are persistent, well-observed nodes that the temporal consistency check cannot reject. Both stem from the segmentation model's behavior on nadir imagery, which is under-represented in foundation-model pretraining.

\begin{table}[t]
\centering
\caption{Object localization error over true positives, in meters. On is the fraction of nodes inside the labeled object.}
\label{tab:localization}
\footnotesize
\setlength{\tabcolsep}{2.1pt}
\begin{tabular}{l rrrr rrrr}
\toprule
 & \multicolumn{4}{c}{Scenic} & \multicolumn{4}{c}{Cladera et al.} \\
\cmidrule(lr){2-5}\cmidrule(lr){6-9}
Site & On $\uparrow$ & MAE $\downarrow$ & Med. $\downarrow$ & Max $\downarrow$ & On $\uparrow$ & MAE $\downarrow$ & Med. $\downarrow$ & Max $\downarrow$ \\
\midrule
Village     & 0.64 & 0.35 & 0.00 & 1.22 & 0.07 & 4.69 & 4.56 & 12.03 \\
Rural       & 0.86 & 0.28 & 0.00 & 2.34 & 0.10 & 4.98 & 5.28 & 13.39 \\
Industrial  & 0.35 & 0.94 & 0.99 & 3.49 & 0.10 & 4.18 & 3.93 & 10.70 \\
Office park & 0.54 & 0.67 & 0.00 & 2.76 & 0.28 & 3.87 & 4.15 & 11.52 \\
Camp        & 0.63 & 0.78 & 0.00 & 3.66 & 0.19 & 4.25 & 4.05 & 10.36 \\
\midrule
All         & \textbf{0.51} & \textbf{0.72} & \textbf{0.00} & \textbf{3.66} & 0.16 & 4.23 & 4.08 & 13.39 \\
\bottomrule
\end{tabular}
\end{table}

\begin{figure*}[t]
\centering
\begin{tikzpicture}
\begin{groupplot}[
  group style={group size=5 by 1, horizontal sep=8pt, ylabels at=edge left, yticklabels at=edge left},
  clean, width=0.235\textwidth, height=3.2cm,
  xmin=0, xmax=14, ymin=0, ymax=1.02,
  xtick={0,5,10}, ytick={0,0.5,1}, yticklabels={0\%,50\%,100\%},
  every axis plot/.append style={const plot mark left},
]
\nextgroupplot[title=Village, ylabel={fraction of objects}, legend to name=cdflegend]
\addplot[scenic] table {plots/data/cdf_village_s.dat}; \addlegendentry{Scenic}
\addplot[tfr] table {plots/data/cdf_village_t.dat}; \addlegendentry{Cladera et al.~\cite{clader2025airground}}
\draw[gridgray] (axis cs:2,0) -- (axis cs:2,1.02);
\node[font=\tiny, color=inkgray, anchor=south east] at (axis cs:13.8,0.02) {$n$=14/14};
\nextgroupplot[title=Rural]
\addplot[scenic] table {plots/data/cdf_rural2_s.dat};
\addplot[tfr] table {plots/data/cdf_rural2_t.dat};
\draw[gridgray] (axis cs:2,0) -- (axis cs:2,1.02);
\node[font=\tiny, color=inkgray, anchor=south east] at (axis cs:13.8,0.02) {$n$=14/10};
\nextgroupplot[title=Industrial, xlabel={distance from object node to labeled object (m)}]
\addplot[scenic] table {plots/data/cdf_industrial_s.dat};
\addplot[tfr] table {plots/data/cdf_industrial_t.dat};
\draw[gridgray] (axis cs:2,0) -- (axis cs:2,1.02);
\node[font=\tiny, color=inkgray, anchor=south east] at (axis cs:13.8,0.02) {$n$=62/49};
\nextgroupplot[title=Office park]
\addplot[scenic] table {plots/data/cdf_officepark_s.dat};
\addplot[tfr] table {plots/data/cdf_officepark_t.dat};
\draw[gridgray] (axis cs:2,0) -- (axis cs:2,1.02);
\node[font=\tiny, color=inkgray, anchor=south east] at (axis cs:13.8,0.02) {$n$=50/32};
\nextgroupplot[title=Camp]
\addplot[scenic] table {plots/data/cdf_camp_s.dat};
\addplot[tfr] table {plots/data/cdf_camp_t.dat};
\draw[gridgray] (axis cs:2,0) -- (axis cs:2,1.02);
\node[font=\tiny, color=inkgray, anchor=south east] at (axis cs:13.8,0.02) {$n$=16/21};
\end{groupplot}
\node[anchor=south] at ($(current bounding box.north)+(0,1pt)$) {\pgfplotslegendfromname{cdflegend}};
\end{tikzpicture}
\caption{Cumulative distribution of the distance from each object node to its labeled object. The vertical line marks 2\,m; $n$ gives the number of true positives for Scenic and Cladera et al.}
\label{fig:localization}
\end{figure*}
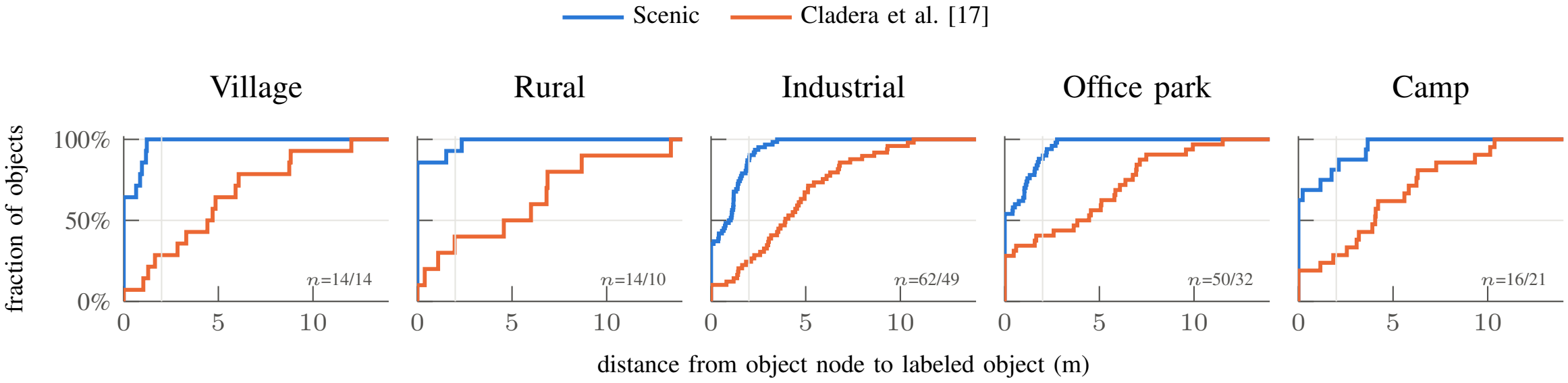

Table~\ref{tab:localization} and Fig.~\ref{fig:localization} give the distribution of node-to-object distance. Half of Scenic's object nodes fall inside the labeled object and 88\% are within 2\,m; the mean error over all 156 true positives is 0.72\,m and no node is more than 3.7\,m from its object. Cladera et al. projects a single detection through the GNSS/INS pose and places 16\% of its nodes on the object with a mean error of 4.2\,m and a tail past 13\,m. Scenic demonstrates a 5.8$\times$ decrease in mean localization error. The median-error gap is large on every site, a direct effect of localizing each object from the bundle-adjusted landmarks inside its mask over all observing frames, rather than from a single pose.

\subsection{Place Density and Traversability}
\label{sec:place_layer}

\begin{table}[t]
\centering
\caption{Place layer. Untraversable is the percentage of place nodes that were localized outside their mask.}
\label{tab:places}
\footnotesize
\setlength{\tabcolsep}{4pt}
\begin{tabular}{l rrrr rrrr}
\toprule
 & \multicolumn{3}{c}{Scenic} & \multicolumn{3}{c}{Cladera et al.} \\
\cmidrule(lr){2-4}\cmidrule(lr){5-7}
Site & Places & Edges & Untrav. & Places & Edges & Untrav. \\
\midrule
Village     & 1056 & 2139 & 0.5\%  & 31  & 60  & 13\% \\
Rural       & 380  & 945  & 1.6\%  & 112 & 222 & 36\% \\
Industrial  & 1720 & 5907 & 1.8\%  & 48  & 94  & 15\% \\
Office park & 2098 & 6765 & 2.4\%  & 88  & 174 & 36\% \\
Camp        & 539  & 1773 & 0.2\%  & 48  & 94  & 42\% \\
\bottomrule
\end{tabular}
\end{table}

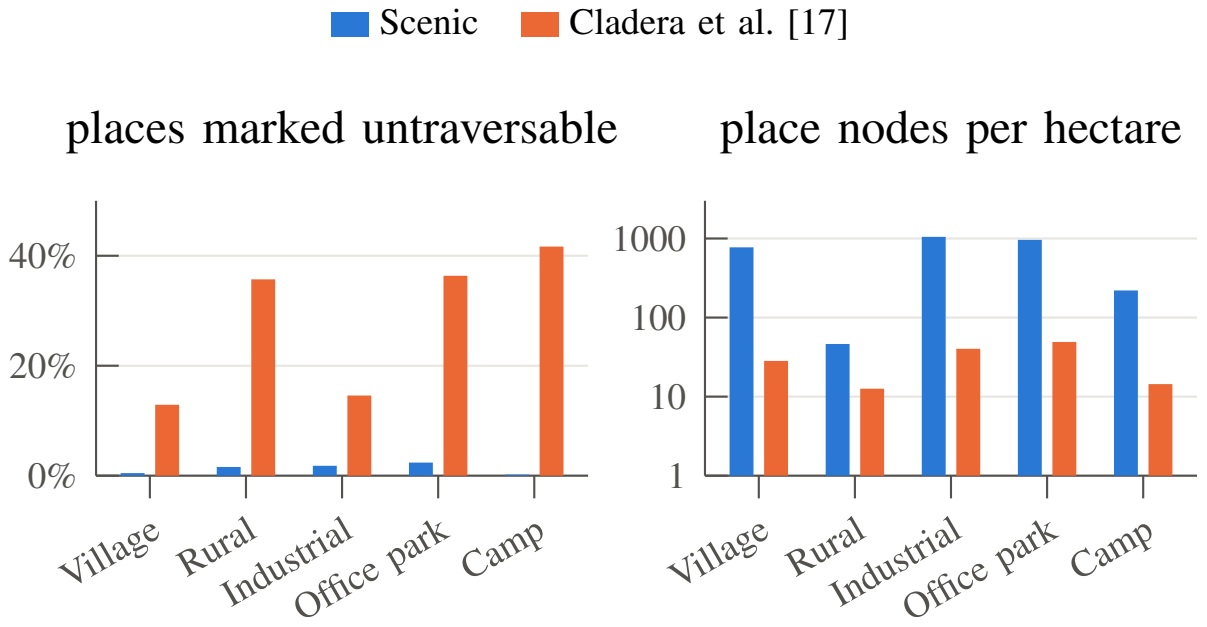
\begin{figure}[t]
\centering
\begin{tikzpicture}
\begin{groupplot}[
  group style={group size=2 by 1, horizontal sep=22pt},
  clean, width=0.56\linewidth, height=3.4cm,
  ybar, /pgf/bar width=4.5pt,
  symbolic x coords={Village,Rural,Industrial,Office park,Camp}, xtick=data,
  x tick label style={rotate=30, anchor=north east, font=\scriptsize, xshift=2pt, yshift=1pt},
  enlarge x limits=0.14,
  legend image code/.code={\fill[#1] (0cm,-0.08cm) rectangle (0.25cm,0.08cm);},
]
\nextgroupplot[title={places marked untraversable}, ymin=0, ymax=0.5, ytick={0,0.2,0.4}, yticklabels={0\%,20\%,40\%}, legend to name=placelegend]
\addplot[fill=scenicblue, draw=none] table[x=site, y=sUntrav] {plots/data/places.dat}; \addlegendentry{Scenic}
\addplot[fill=tfrorange, draw=none] table[x=site, y=tUntrav] {plots/data/places.dat}; \addlegendentry{Cladera et al.~\cite{clader2025airground}}
\nextgroupplot[title={place nodes per hectare}, ymode=log, ymin=1, ymax=3000, log origin=infty, minor y tick num=0, yminorticks=false, ytick={1,10,100,1000}, yticklabels={1,10,100,1000}]
\addplot[fill=scenicblue, draw=none] table[x=site, y=sDens] {plots/data/places.dat};
\addplot[fill=tfrorange, draw=none] table[x=site, y=tDens] {plots/data/places.dat};
\end{groupplot}
\node[anchor=south] at ($(current bounding box.north)+(0,1pt)$) {\pgfplotslegendfromname{placelegend}};
\end{tikzpicture}
\caption{Place layer per site: fraction of untraversable place nodes (left) and place-node density (right, log scale).}
\label{fig:places}
\end{figure}

Scenic discretizes every road mask into a lattice of place nodes rather than emitting one node per frame, so its place layer is one to two orders of magnitude denser than that of Cladera et al.: 46--1075 nodes per hectare against 13--49 (Table~\ref{tab:places}, Fig.~\ref{fig:places}). Rural is the sparse outlier at 380 nodes over 8.2\,ha because it has a narrow road running through a large forest and field area, so very little of the environment is actually traversable. Nodes are classified as untraversable if they lie outside of their mask when localized. Scenic shows a 21$\times$ decrease in misclassifications of traversable nodes over the existing method.

\subsection{Traversability Score Evaluation}
\label{sec:traverability}

\begin{figure}[htbp]
    \centering
    \begin{subfigure}{0.48\linewidth}
        \centering
        \includegraphics[width=\linewidth]{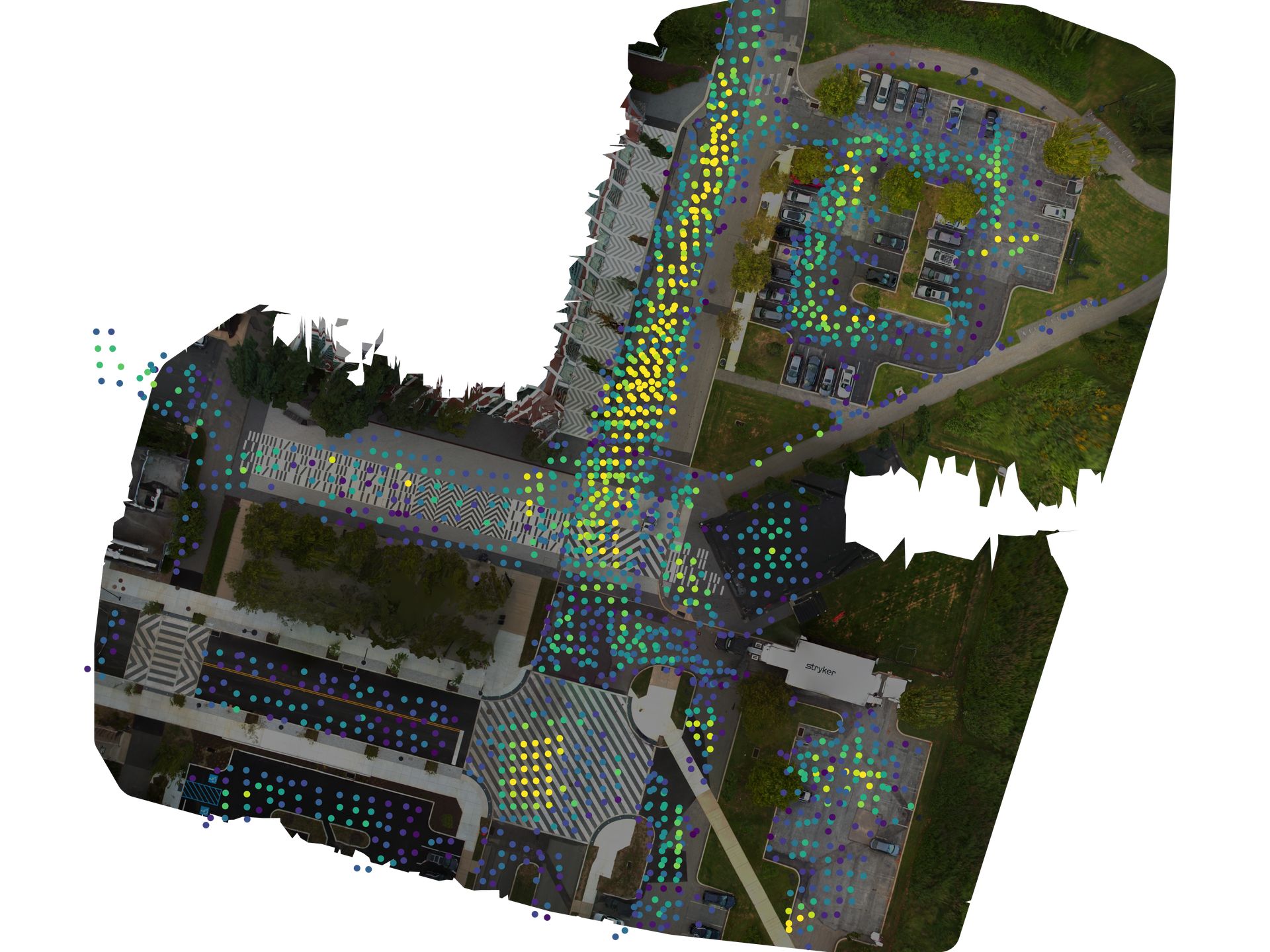}
        \caption{Traversability heatmap}
        \label{fig:scenic-trav}
    \end{subfigure}
    \hfill
    \begin{subfigure}{0.48\linewidth}
        \centering
        \includegraphics[width=\linewidth]{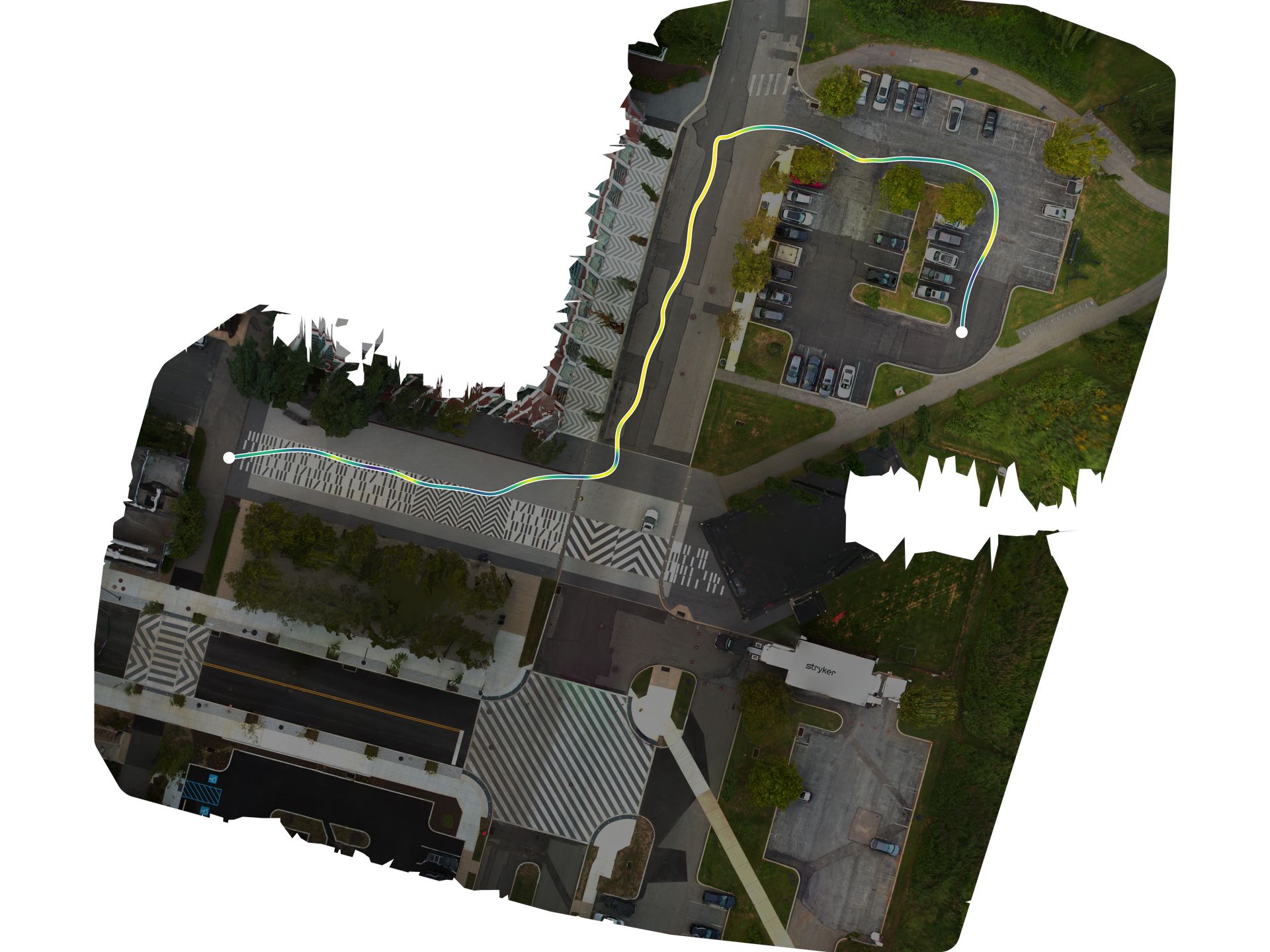}
        \caption{Planned route}
        \label{fig:scenic-route}
    \end{subfigure}

    \vspace{0.3em}

    \begin{tikzpicture}
        \begin{axis}[
            hide axis,
            scale only axis,
            width=0.7\linewidth,
            height=0pt,
            colormap name=viridis,
            colorbar horizontal,
            colorbar style={
                width=0.7\linewidth,
                height=0.3cm,
                xtick={0,1},
                xticklabels={Low, High},
            },
            point meta min=0,
            point meta max=1,
        ]
            \addplot [draw=none] coordinates {(0,0)};
        \end{axis}
    \end{tikzpicture}

    \caption{Scenic traversability estimation on office park where 1 is more traversable and 0 is less traversable. (a) depicts a heatmap of the predicted scores. (b) an example path planned with Dijkstra's algorithm and then smoothed.}
    \label{fig:traversability}
\end{figure}
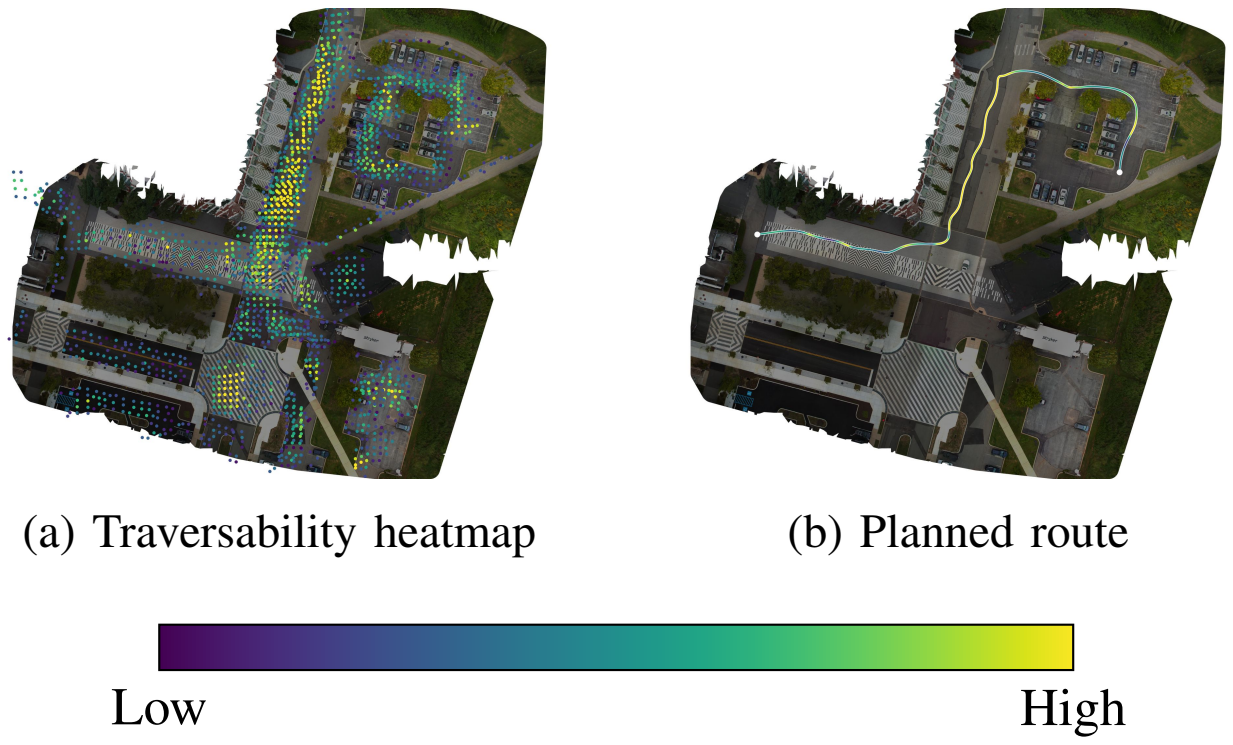

Fig.~\ref{fig:traversability}(a) shows the traversability score heatmap over the Office park orthomosaic. The score drops where the road narrows or is bordered by objects and stays high on open pavement. There is no ground truth for clearance short of labeling road geometry, so we compare the online score against an offline reference. The orthomosaic is segmented with the same open-set model (SAM~3), and the normalized distance transform of its road mask is sampled at each place node. This acts as a consistency check rather than ground truth.

\begin{figure}[t]
\centering
\begin{tikzpicture}
\begin{axis}[
  clean, width=\linewidth, height=5.6cm,
  xmin=0, xmax=1, ymin=0, ymax=1,
  xtick={0,0.25,0.5,0.75,1}, ytick={0,0.25,0.5,0.75,1},
  xlabel={wide places flagged (false positive rate)},
  ylabel={narrow places flagged (true positive rate)},
  xmajorgrids,
  legend pos=south east, legend cell align=left,
  legend style={font=\scriptsize, draw=none, fill=none, legend columns=1},
  legend image post style={line width=1.1pt},
  every axis plot/.append style={line width=1.1pt},
]
\addplot[gridgray, line width=0.6pt, forget plot] coordinates {(0,0) (1,1)};
\addplot[scenicblue] table {plots/data/roc_village.dat}; \addlegendentry{Village (0.89)}
\addplot[color={rgb,255:red,27;green,175;blue,122}] table {plots/data/roc_rural.dat}; \addlegendentry{Rural (0.69)}
\addplot[tfrorange] table {plots/data/roc_industrial.dat}; \addlegendentry{Industrial (0.66)}
\addplot[color={rgb,255:red,74;green,58;blue,167}] table {plots/data/roc_officepark.dat}; \addlegendentry{Office park (0.70)}
\addplot[color={rgb,255:red,237;green,161;blue,0}] table {plots/data/roc_camp.dat}; \addlegendentry{Camp (0.67)}
\end{axis}
\end{tikzpicture}
\caption{ROC obtained by comparing the traversability score assigned by Scenic against the score from the orthomosaic reference.}
\label{fig:traversability_roc}
\end{figure}
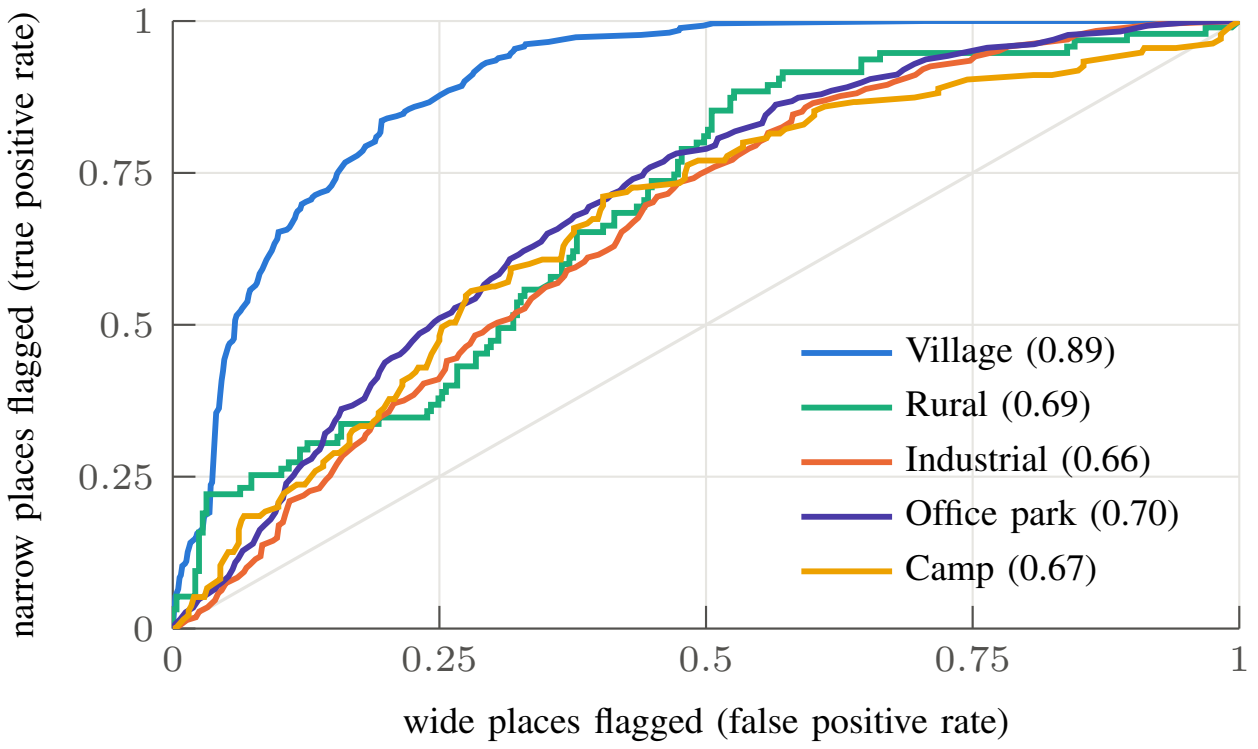

A downstream planner no longer has a dense map on which to check clearance, so we ask whether the score alone identifies the places the reference considers narrowest. Fig.~\ref{fig:traversability_roc} sweeps a threshold on the score and plots the fraction of the narrowest quarter of places that fall below it against the fraction of the remaining places that do. The narrow places are separable on every site, with an area under the curve of 0.66--0.89. Agreement is highest at Village, where open ground between the container rows lets the score use its full range, and 0.66--0.70 on the other four sites, where parked vehicles and trees bound the per-frame clearance in most frames and compress the score into a narrow band.

Fig.~\ref{fig:traversability}(b) shows a path planned over the Office park place layer with Dijkstra's algorithm, using each node's inverse traversability score as its cost, and then smoothed. On all five sites the planner returns paths a ground robot could reasonably traverse, showing the place layer gives a basis for reasoning about traversability rather than only about connectivity.

\subsection{Runtime}
\label{sec:results_runtime}

\begin{figure}[!t]
\centering
\definecolor{agxblue}{RGB}{143,184,232}
\definecolor{nxblue}{RGB}{196,216,242}
\begin{tikzpicture}
\begin{axis}[
  clean, width=\columnwidth, height=3.8cm,
  ybar, /pgf/bar width=3.2pt,
  ymin=0, ymax=11.5, ytick={0,2,4,6,8,10},
  ylabel={update rate (Hz)}, ylabel style={yshift=-4pt},
  symbolic x coords={tracking,segmentation,projection,node,GVIO,bundle adj.,scene graph},
  xtick={tracking,segmentation,projection,node,GVIO,bundle adj.,scene graph},
  x tick label style={font=\scriptsize, rotate=25, anchor=north east, xshift=2pt, yshift=1pt},
  enlarge x limits=0.09,
  unbounded coords=jump,
  legend to name=runtimelegend, legend columns=4,
  legend image code/.code={\fill[#1] (0cm,-0.08cm) rectangle (0.25cm,0.08cm);},
]
\addplot[fill=inkgray, draw=none] table[x=stage, y=laptop] {plots/data/runtime.dat}; \addlegendentry{Laptop}
\addplot[fill=scenicblue, draw=none] table[x=stage, y=thor] {plots/data/runtime.dat}; \addlegendentry{Thor}
\addplot[fill=agxblue, draw=none] table[x=stage, y=agx] {plots/data/runtime.dat}; \addlegendentry{AGX Orin}
\addplot[fill=nxblue, draw=none] table[x=stage, y=nx] {plots/data/runtime.dat}; \addlegendentry{Orin NX}
\draw[inkgray, dashed, line width=0.5pt] (axis cs:tracking,10) -- (axis cs:scene graph,10);
\node[anchor=south east, font=\scriptsize, color=inkgray, inner sep=1pt] at (axis cs:scene graph,10) {camera, 10\,Hz};
\end{axis}
\node[anchor=south] at ($(current bounding box.north)+(0,1pt)$) {\pgfplotslegendfromname{runtimelegend}};
\end{tikzpicture}
\caption{Per-stage update rate on four platforms tested on the Industrial site. Tracking, mask projection, node processing and VIO consume every frame and are bound to the camera. Segmentation and bundle adjustment run asynchronously at their own rates.}
\label{fig:runtime}
\end{figure}
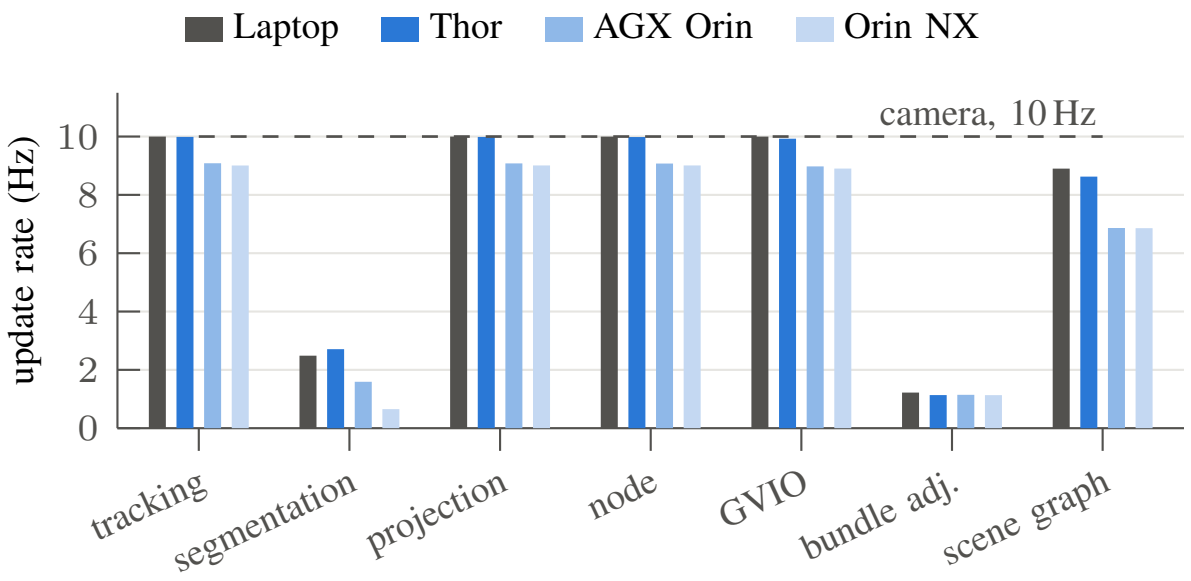

Fig.~\ref{fig:runtime} reports the throughput on a laptop with an Intel i9-13900H CPU and RTX2000 Ada GPU compared to three embedded computers: NVIDIA Jetson Thor, Jetson AGX Orin and Jetson Orin NX. Segmentation is the only stage that scales with the GPU, from 2.7\,Hz on Thor to 0.65\,Hz on the Orin NX. It is decoupled from the frame pipeline, with masks propagated by the tracker homography between segmentations, so the place and object layers still update at the frame rate and a segmentation every 1.5\,s at 40\,m covers each patch of ground several times before it leaves the field of view. Bundle adjustment solves the 12-keyframe window in 54--65\,ms on the Jetsons and 23\,ms on the laptop, against roughly 0.9\,s between keyframes, and the scene graph is republished at 6.9\,Hz on both Orins and 8.6\,Hz on Thor. Despite segmentation being $4\times$ slower on the Orin NX compared to the laptop the graphs were evaluated on, the generated graph still has 1261 place nodes and 71 objects, a reasonable density for the site.

\section{Conclusion} \label{sec:conc}
In this work, we presented Scenic, a system that constructs a 3D scene graph in real time from a UAV with a monocular nadir camera, 9-DoF IMU and GPS. Scenic enables scene graph construction from overhead UAVs through a method that does not rely on dense depth. We evaluated Scenic on five datasets, showing that it can build semantically and metrically accurate scene graphs in large outdoor environments. We also validated Scenic's capability for downstream UGV planning by evaluating the path produced on the test sites and showed it can run in real time on embedded platforms.

Future work includes semantically and geometrically informed region clustering inspired by the approach of Strader et al. \cite{strader2024indoor}, enabling downstream queries such as \semanticquery{identify the red car in the south parking lot}. We also envision an active perception system, in which UAVs decide which regions to explore based on mission requirements, with multiple working collaboratively on a single graph. 
Finally, Scenic enables a larger air-ground collaboration system to explore unknown environments, in which both aerial and ground robots operate together on an exploration mission.

\bibliographystyle{IEEEtran}

\bibliography{IEEEabrv, refrences}

\end{document}